\documentclass[journal,twoside,web]{ieeecolor}
\usepackage{generic}
\usepackage{cite}
\usepackage{amsmath,amssymb,amsfonts}
\usepackage{graphicx}
\usepackage{algorithm}
\usepackage[noend]{algorithmic}

\usepackage{hyperref}
\hypersetup{hidelinks=true}
\usepackage{textcomp}
\usepackage{booktabs}
\usepackage{tabularx}
\usepackage{multirow}
\usepackage{colortbl}
\usepackage{orcidlink}
\providecommand{\refname}{References}

\makeatletter
\def\thebibliography#1{\section*{References}%
    \footnotesize \vskip 0.3\baselineskip plus 0.1\baselineskip minus 0.1\baselineskip%
    \list{\@biblabel{\@arabic\c@enumiv}}%
    {\settowidth\labelwidth{\@biblabel{#1}}%
    \leftmargin\labelwidth
    \advance\leftmargin\labelsep\relax
    \itemsep 0pt plus 0.5pt\relax%
    \usecounter{enumiv}%
    \let\p@enumiv\@empty
    \renewcommand\theenumiv{\@arabic\c@enumiv}}%
    \let\@IEEElatexbibitem\bibitem%
    \def\bibitem{\@IEEEbibitemprefix\@IEEElatexbibitem}%
    \sloppy\clubpenalty4000\widowpenalty4000%
    \sfcode`\.=1000\relax}
\makeatother

\def\BibTeX{{\rm B\kern-.05em{\sc i\kern-.025em b}\kern-.08em
    T\kern-.1667em\lower.7ex\hbox{E}\kern-.125emX}}
\begin{document}
\title{Surface-Structured Deformation Graphs for Dynamic 3D Gaussian Splatting in Colonoscopy}
\author{
Van~Bang~Nguyen
~\orcidlink{0009-0000-2959-7654}
, Duc~Manh~Do
~\orcidlink{0009-0006-0869-9815}
Xiem~HoangVan$^\dagger$~\orcidlink{0000-0002-7524-6529},
 and  Thanh~Nguyen~Canh$^\dagger$~\orcidlink{0000-0001-6332-1002}\IEEEmembership{Member, IEEE}
\thanks{Van Bang Nguyen, Duc Manh Do, Xiem HoangVan and Thanh Nguyen Canh are with Vietnam National University, University of Engineering and Technology, Hanoi 100000, Viet Nam.}
\thanks{Thanh Nguyen Canh is also with Japan Advanced Institute of Science and Technology, Ishikawa, 923-1211, Japan.}
\thanks{Xiem HoangVan and Thanh Nguyen Canh are equally corresponding authors(e-mail: xiemhoang@vnu.edu.vn, thanhnc@jaist.ac.jp).}
}

\maketitle

\begin{abstract}
Dynamic three-dimensional (3D) reconstruction from colonoscopy video can support mucosal coverage assessment, retrospective review, and navigation. This is difficult because the wall deforms and folds within a narrow lumen. Existing dynamic 3D Gaussian Splatting methods predict deformation per Gaussian and regularize it over Euclidean neighborhoods, which is costly and couples opposite walls. We present ColonGraph, a dynamic Gaussian Splatting method that shares tissue motion along the colon surface through a sparse deformation graph. It links Gaussians by surface orientation and shared node support and lifts these links to a geodesic control-node graph. A shared network predicts motion at these nodes, message passing coordinates them, and learned blending transfers it to the Gaussians. Adaptive local nodes and bounded residuals recover fine deformation, and a time-conditioned appearance branch absorbs moving-light color changes. On DynamicColon, C3VDv2, and EndoMapper, ColonGraph achieved the highest peak signal-to-noise ratio and structural similarity and reduced the DynamicColon Chamfer distance by 76\% relative to ColonSplat, the strongest baseline. It also trained in less than half the time of ColonSplat, rendered at 72 frames per second on average, and used 1.76~GiB of peak training memory. These results show that sharing motion through a sparse surface-aware graph can improve rendering and geometric accuracy without the cost of per-Gaussian deformation fields. The code and video are available at \url{https://github.com/pairs-lab/colonGS}.
\end{abstract}


\section{Introduction}
\label{sec:introduction}

Colonoscopy is the gold-standard procedure for colorectal cancer screening and polyp detection~\cite{azagra2023endomapper}. Clinicians inspect a deformable, mucus-covered tubular organ through a narrow two-dimensional (2D) field of view, without three-dimensional (3D) spatial guidance. A dynamic 3D reconstruction can quantify mucosal coverage to reveal missed regions and support navigation, retrospective review, and realistic simulation~\cite{rau2024simcol3d}. Such a reconstruction is clinically useful only if its geometry is accurate and it runs on modest hardware.

Dynamic 3D reconstruction in colonoscopy is difficult because the camera moves through a narrow lumen whose wall deforms with peristalsis. The mucosa has weak, repetitive texture and specular reflections, and the light moves with the camera and changes the brightness between frames. Early methods based on per-frame depth, simultaneous localization and mapping (SLAM), and non-rigid warp fields suffered from depth noise, scarce texture, and fast deformation~\cite{rau2024simcol3d}. Neural radiance fields for deformable tissue~\cite{wang2022endonerf} improved view synthesis but train and render slowly. In contrast, 3D Gaussian Splatting (3DGS)~\cite{kerbl20233dgs} renders Gaussian primitives in real time, and its dynamic extensions for endoscopy~\cite{liu2025endogaussian,huang2024endo4dgs,gao2026endordgs} mostly target laparoscopic scenes with an open cavity and a nearly static camera. In colonoscopy, observed regions quickly leave the field of view as the scope advances. Smolak-Dy{\.z}ewska et al.~\cite{smolak2026colonsplat} showed that general dynamic 3DGS methods then overfit the training views without recovering the wall motion. They proposed ColonSplat with the DynamicColon benchmark, whose test views follow a separate camera path.

\begin{figure}[t]
\centering
\includegraphics[width=0.85\linewidth]{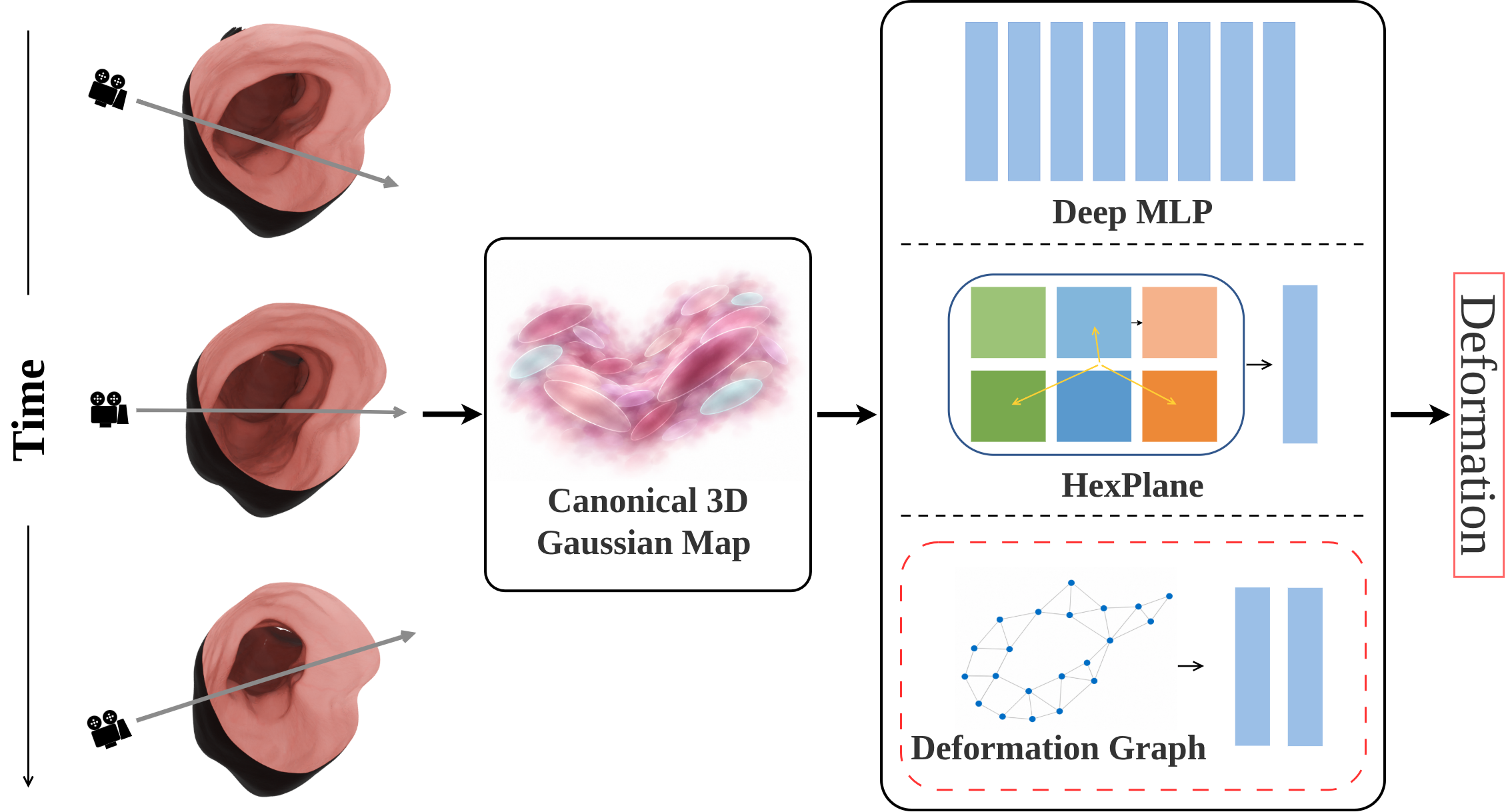}
\caption{Deformation models for dynamic colonoscopy reconstruction. Deep MLP~\cite{yang2024deformable} and HexPlane~\cite{wu20244dgs,smolak2026colonsplat} methods deform every Gaussian independently, whereas ColonGraph (red dashed box) predicts shared motion at sparse surface-connected control nodes and blends it to the Gaussians.}
\label{fig:paradigm_comparison}
\end{figure}

Despite this progress, two limitations remain in colonoscopy. First, current methods predict deformation independently for every Gaussian (Fig.~\ref{fig:paradigm_comparison}), with a deep multilayer perceptron (MLP)~\cite{yang2024deformable} or a HexPlane encoding~\cite{wu20244dgs,smolak2026colonsplat}. A colon segment holds hundreds of thousands of Gaussians, and those on one tissue patch move almost identically. Querying a deformation field at all $N$ Gaussians is therefore redundant and costs optimization time and graphics processing unit (GPU) memory. Sparse control points~\cite{huang2024scgs} remove much of this redundancy, but a coarse control field cannot represent localized peristaltic contractions. Second, current methods ignore the surface structure of the colon. During peristalsis, regions adjacent along the mucosa deform together, whereas opposite walls across a narrow lumen, or the two sides of a fold, move largely independently even when close in 3D. Per-Gaussian deformation and Euclidean regularization thus weaken motion consistency within tissue and couple separate walls, which distorts the geometry and blurs luminal contours.

ColonGraph addresses both limitations through one principle. Tissue motion should be shared along the colon surface at sparse control nodes and refined only where it is insufficient (red dashed box in Fig.~\ref{fig:paradigm_comparison}). ColonGraph lifts surface-aware links between Gaussians to a geodesic graph over $M \ll N$ control nodes, predicts motion at these nodes, and blends it to the Gaussians. Adaptive local nodes and bounded residuals refine it where it underfits, and a time-conditioned appearance branch keeps moving-light color changes out of the geometry. On the synthetic DynamicColon, the phantom C3VDv2, and the clinical EndoMapper datasets, ColonGraph improves rendering quality and 3D geometric accuracy over five dynamic 3DGS methods, and it trains faster with less memory. Our main contributions are summarized as follows:
\begin{itemize}
    \item \textbf{Surface-aware dual-level graph.} We link Gaussians by surface orientation and shared node support and lift these links to geodesic control nodes, so that motion is coupled along the wall rather than across the lumen.
    \item \textbf{Multi-level sparse deformation.} We predict shared motion only at sparse control nodes, coordinate it by message passing and learned blending, and add adaptive local nodes and bounded residuals where it is insufficient.
    \item \textbf{Decoupled appearance with surface-structured regularization.} We separate moving-light color changes from geometry by a time-conditioned appearance branch and regularize the macro, micro, and canonical geometry on the surface graph to keep the wall smooth and intact.
\end{itemize}

\section{Related Work}
\label{sec:related_work}

\subsection{3D Gaussian Splatting for Colonoscopy and Dynamic Endoscopy}
Several pipelines adapt 3DGS~\cite{kerbl20233dgs} to the tubular geometry and moving light of colonoscopy. Gaussian Pancakes~\cite{bonilla2024pancakes} flattens the Gaussians onto the colon surface with depth and geometric regularization to suppress floating artifacts. PR-ENDO~\cite{kaleta2025prendo} and LumenGSLAM~\cite{leni2026lumengslam} integrate physically based rendering into 3DGS to separate diffuse mucosal appearance from view-dependent specular highlights, and NFL-BA~\cite{dunnbeltran2025nflba} models the near-field light in SLAM. These methods improve surface alignment and photometric realism, but they treat the colon as rigid.

Dynamic 3DGS methods attach a time-dependent deformation field to canonical Gaussians, either an MLP~\cite{yang2024deformable} or a HexPlane encoding~\cite{wu20244dgs,cao2023hexplane}. In surgical endoscopy, EndoGaussian~\cite{liu2025endogaussian}, Endo-4DGS~\cite{huang2024endo4dgs}, SurgicalGS~\cite{chen2025surgicalgs}, Endo-4DGX~\cite{huang2025endo4dgx}, and EndoRD-GS~\cite{gao2026endordgs} combine such fields with depth priors, illumination correction, or modulated temporal bases. Endo4DGSLAM~\cite{wang2026endo4dgslam} brings deformable Gaussians into non-rigid endoscopic SLAM. Most of these methods target open surgical cavities with nearly static cameras. ColonSplat~\cite{smolak2026colonsplat} addresses colonoscopy directly with a per-Gaussian HexPlane deformation, bounded rotation and scale updates, frozen opacity, multiplicative color offsets, and Euclidean $k$-nearest-neighbor (KNN) regularization in the canonical space.

In summary, colonoscopy-specific methods treat the wall as rigid, and dynamic methods deform every Gaussian independently or relate them only by Euclidean distance. ColonGraph instead predicts shared motion at $M \ll N$ control nodes linked along the surface and separates moving-light color changes with a time-conditioned appearance branch.

\subsection{Sparse Graph-Guided Deformation and Surface-Aware Motion Modeling}
Non-rigid deformation over a sparse graph of control nodes originates in Embedded Deformation~\cite{sumner2007embedded}, and graph neural networks formalize message passing over such graphs~\cite{gilmer2017mpnn}. RVDeformer~\cite{wang2026rvdeformer} deforms a cardiac surface from sparse point clouds. EndoSD-SLAM~\cite{wang2025endosdslam} couples a sparse deformable keypoint map with dense 3DGS for real-time SLAM on colonoscopy scenes, but its keypoints mainly stabilize camera tracking rather than propagate motion to the Gaussians. For dynamic 3DGS, SC-GS~\cite{huang2024scgs} drives the Gaussians with sparse control points and isotropic radial skinning weights, and MoSca~\cite{lei2025mosca} builds 4D motion scaffolds from monocular video. SpeeDe3DGS~\cite{tu2026speede3dgs} accelerates deformable 3DGS by sharing rigid motions among motion-clustered Gaussians.

In summary, sparse control methods group nodes by Euclidean distance or motion similarity. In a folded lumen, they couple wall segments that are close in 3D but far apart along the mucosa, and coarse nodes alone underfit localized contractions. ColonGraph instead links nodes along the surface and adds adaptive local nodes for localized motion.

\section{ColonGraph Methodology}
\label{sec:method}

\begin{figure*}[t]
\centering
\includegraphics[width=0.93\textwidth]{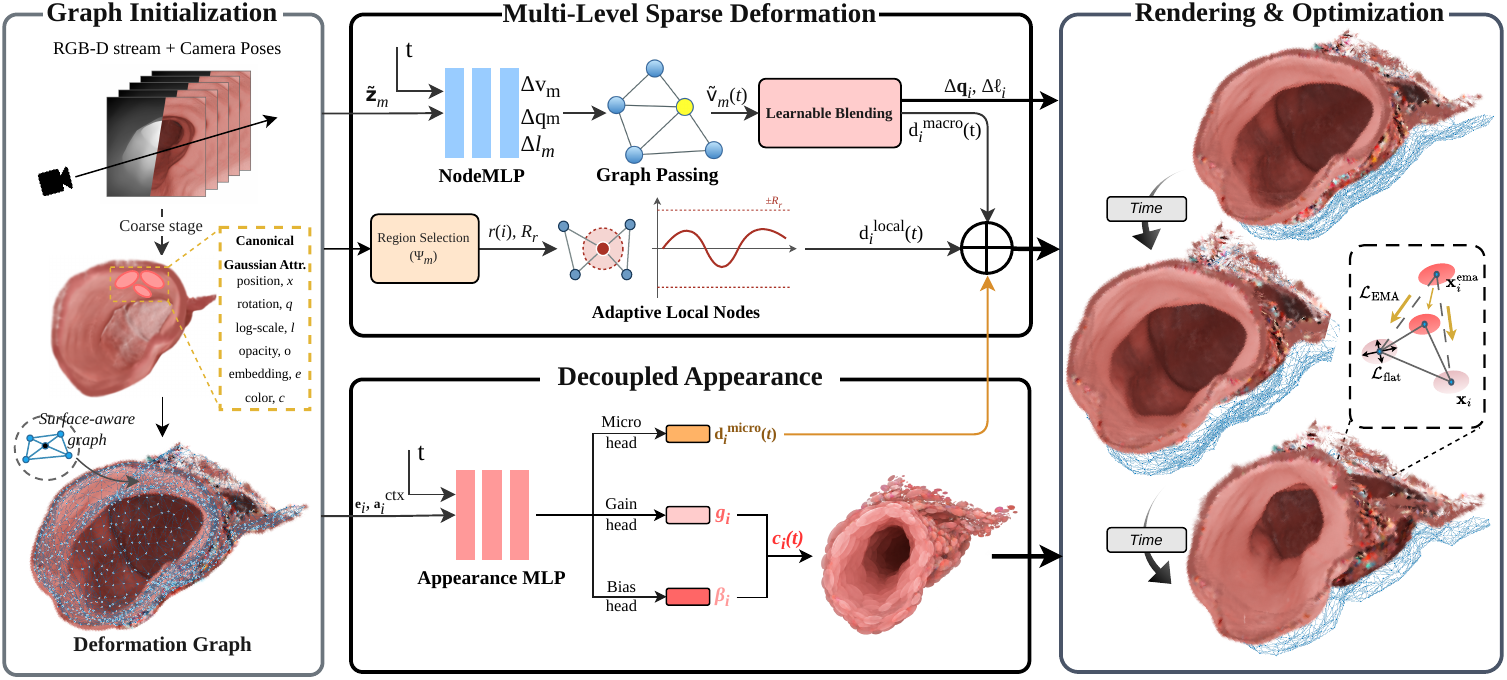}
\caption{Overview of ColonGraph. Canonical Gaussians are organized into a surface-aware dual-level graph, and the multi-level sparse deformation and decoupled appearance modules predict their time-varying geometry and color for differentiable rendering.}
\label{fig:overview}
\end{figure*}

Fig.~\ref{fig:overview} summarizes ColonGraph. After a short warm-up, it organizes the canonical Gaussians into a surface-aware dual-level graph (Section~\ref{subsec:surface_graph}). A multi-level deformation model transfers shared motion from sparse control nodes to the Gaussians along this graph (Section~\ref{subsec:deformation}). A decoupled appearance branch predicts time-varying color and bounded residuals (Section~\ref{subsec:appearance}), and surface-structured regularization with a progressive schedule stabilizes training (Section~\ref{subsec:optimization}).

\subsection{Preliminaries and Framework Overview}
\label{subsec:overview}

In 3DGS, a scene is represented as a set of $N$ anisotropic 3D Gaussians. Each primitive $i$ has a center $\mathbf{x}_i \in \mathbb{R}^3$, a rotation quaternion $\mathbf{q}_i \in \mathbb{R}^4$, a log-scale vector $\boldsymbol{\ell}_i \in \mathbb{R}^3$, an opacity logit $o_i \in \mathbb{R}$ mapped by the sigmoid $\sigma(o_i)$, and a view-independent RGB color $\mathbf{c}_i \in \mathbb{R}^3$. Its covariance is factorized as $\boldsymbol{\Sigma}_i = \mathbf{R}_i\mathbf{S}_i\mathbf{S}_i^\top\mathbf{R}_i^\top$, where $\mathbf{R}_i$ is the rotation matrix of $\mathbf{q}_i$ and $\mathbf{S}_i = \mathrm{diag}(\exp \boldsymbol{\ell}_i)$. Differentiable rasterization alpha-blends the projected Gaussians in front-to-back order, giving the color $\hat{\mathbf{I}}(\mathbf{u})$ and expected depth $\hat{D}(\mathbf{u})$ of pixel $\mathbf{u}$ as
\begin{equation}
\hat{\mathbf{I}}(\mathbf{u}) = \sum_{i} T_i\,\alpha_i\,\mathbf{c}_i,
\quad
\hat{D}(\mathbf{u}) = \frac{\sum_{i} T_i\,\alpha_i\,d_i}{\sum_{i} T_i\,\alpha_i},
\label{eq:render}
\end{equation}
where $\alpha_i$ is the projected 2D opacity of primitive $i$, $T_i = \prod_{j<i}(1-\alpha_j)$ is the accumulated transmittance, and $d_i$ is the depth of primitive $i$ along the viewing ray. Pixels that no Gaussian covers receive zero depth.

ColonGraph takes a colonoscopy sequence $\{\mathbf{I}_t, \mathbf{D}_t\}$ of RGB images and depth maps with known intrinsics and camera poses, where $t \in [0,1]$ is the normalized timestamp. The depth maps may be ground truth or monocular estimates of unknown scale. The output is a set of $N$ canonical Gaussians $\mathcal{G}^0$ with deformation and appearance models that render the colon at any time $t$ from any camera pose. The canonical Gaussians are initialized from the input geometry, and $N$ stays fixed without densification or pruning, so that the graph remains valid. After a brief static warm-up, we select $M \ll N$ geometry control nodes $\mathcal{V}_G = \{\mathbf{z}_m\}_{m=1}^M$ among the canonical Gaussians by farthest point sampling. At time $t$, the position of Gaussian $i$ is the multi-level composition
\begin{equation}
\mathbf{x}_i(t) = \mathbf{x}_i + \mathbf{d}_i^{\mathrm{macro}}(t) + \mathbf{d}_i^{\mathrm{micro}}(t) + \mathbf{d}_i^{\mathrm{local}}(t),
\label{eq:pos_comp}
\end{equation}
where $\mathbf{d}_i^{\mathrm{macro}}(t)$ is the shared regional motion blended from the control nodes, $\mathbf{d}_i^{\mathrm{micro}}(t)$ is a bounded per-Gaussian refinement, and $\mathbf{d}_i^{\mathrm{local}}(t)$ is the motion of adaptive local nodes in regions with complex dynamics. The macro branch also supplies the rotation and scale updates, and a decoupled appearance branch predicts the time-varying color $\mathbf{c}_i(t)$. Neither branch depends on the viewing direction, so all viewpoints observe the same 3D geometry at a given time $t$.

\subsection{Surface-Aware Dual-Level Graph Construction}
\label{subsec:surface_graph}

\begin{figure}[t]
\centering
\includegraphics[width=0.91\columnwidth]{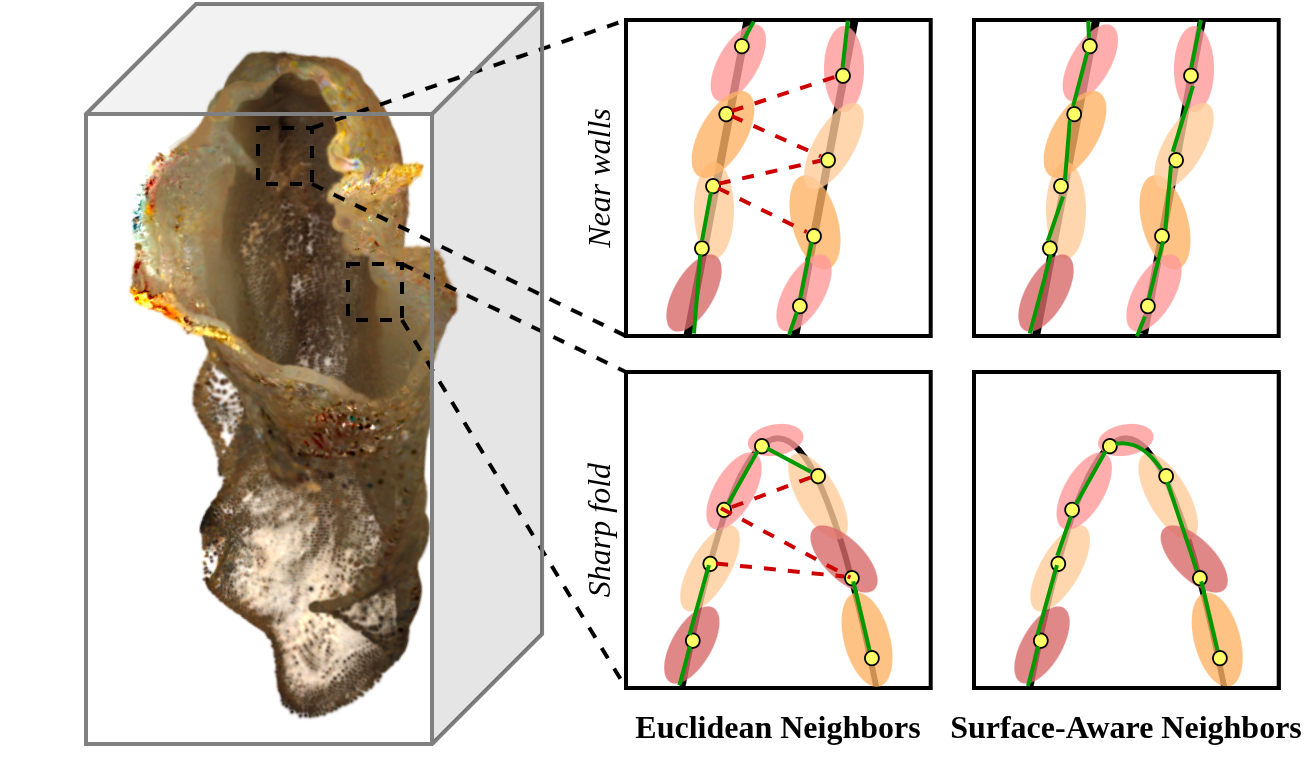}
\caption{Euclidean and surface-aware neighborhoods on near walls (top) and a sharp fold (bottom). Euclidean KNN links cross the lumen and the fold (red dashed lines), whereas both levels of the ColonGraph graph follow the mucosal surface (green solid lines).}
\label{fig:surface_graph}
\end{figure}

The graph determines which Gaussians and which control nodes share motion, so it must follow the colon surface. ColonGraph therefore builds a dual-level graph from the warmed-up canonical geometry (Fig.~\ref{fig:surface_graph}) without reconstructing an explicit mesh. The lower level connects Gaussians, and the upper level connects control nodes. To initialize both levels, each Gaussian $i$ is attached to its $K_0$ nearest geometry nodes $\mathcal{S}_i^0$ with normalized inverse-distance weights $p_{im}^0$.

\subsubsection{Surface-Aware Gaussian Neighborhood Graph}
For each Gaussian $i$, we gather a candidate pool of its $K_{\mathrm{cand}}$ nearest Euclidean neighbors and estimate its unit surface normal $\boldsymbol{\nu}_i \in \mathbb{R}^3$ by principal component analysis (PCA)~\cite{hoppe1992surface} over its $K_{\mathrm{pca}}$ nearest canonical neighbors. The normal lets us penalize links that leave the local tangent plane, but it is noisy at high curvature. We therefore add a second cue, the overlap between the initial control-node supports of Gaussians $i$ and $j$,
\begin{equation}
s_{ij} = \sum_{m \in \mathcal{S}_i^0 \cap \mathcal{S}_j^0} \sqrt{p_{im}^0 p_{jm}^0}.
\label{eq:support_overlap}
\end{equation}
Each candidate link receives the surface-aware cost
\begin{equation}
\mathcal{C}_{ij} = \frac{d_{ij}^S}{h_{ij}^2} = \frac{\|\boldsymbol{\Delta}_{ij}\|_2^2 + \lambda_n (\boldsymbol{\Delta}_{ij}^\top \boldsymbol{\nu}_i)^2}{\big(\epsilon_s + (1 - \epsilon_s) s_{ij}\big)^2},
\label{eq:surface_cost}
\end{equation}
where $\boldsymbol{\Delta}_{ij} = \mathbf{x}_j - \mathbf{x}_i$, $\lambda_n > 0$ penalizes the offset along the normal, and $\epsilon_s \in (0,1)$ keeps the support factor $h_{ij}$ strictly positive. Intuitively, $d_{ij}^S$ stretches distances along $\boldsymbol{\nu}_i$ by a factor of $\sqrt{1+\lambda_n}$, so a candidate across the lumen, mostly along the normal, receives a high cost. The support factor lowers the cost of pairs that share control nodes, whereas a pair without shared support pays $1/\epsilon_s^2$ times its distance cost. The $K_S$ lowest-cost candidates form the directed surface-aware neighborhood $\mathcal{N}_i^S$, with normalized edge weights
\begin{equation}
w_{ij}^S = \frac{h_{ij} \exp\!\left(-d_{ij}^S / (2\sigma_i^2)\right)}{\sum_{k \in \mathcal{N}_i^S} h_{ik} \exp\!\left(-d_{ik}^S / (2\sigma_i^2)\right)},
\label{eq:surface_weights}
\end{equation}
where the adaptive bandwidth $\sigma_i^2 = \max(d_{i,(k_\sigma)}^2, \varepsilon)$ is the squared Euclidean distance to the $k_\sigma$-th selected neighbor in $\mathcal{N}_i^S$, floored by a small constant $\varepsilon$. Once built from the canonical geometry, $(\mathcal{N}_i^S, w_{ij}^S)$ remain fixed during the dynamic optimization and act as a stable structural prior.

\subsubsection{Geodesic Control-Node Graph}
At iteration $\tau = \tau_G$, where $\tau$ counts the iterations after the warm-up, we lift the Gaussian graph to the geometry nodes $\mathcal{V}_G$. Each undirected surface edge between two Gaussians that share control-node support is mapped to their two dominant nodes, weighted by its length and shared support. Node pairs that jointly support a single Gaussian are also connected. The weighted proxy graph over $\mathcal{V}_G$ follows the surface, because all its edges come from surface-aware links or shared supports. Dijkstra shortest paths on this proxy give geodesic distances $d_{\mathrm{geo}}(m,n)$, each node keeps its $K_G$ nearest geodesic neighbors, and the edges are symmetrized, so that every node has at least $K_G$ neighbors. Each node edge $(m,n)$ then receives a motion-gated affinity that combines geodesic proximity with motion compatibility over a set $\mathcal{T}$ of evenly sampled training times,
\begin{equation}
\begin{aligned}
\omega_{mn} &= \exp\!\left(-\frac{d_{\mathrm{geo}}(m,n)^2}{2\sigma_g^2}\right)
\exp\!\left(-\frac{e_{\mathrm{mot}}(m,n)^2}{2\sigma_v^2}\right), \\
e_{\mathrm{mot}}(m,n) &= \sqrt{\frac{1}{|\mathcal{T}|}\sum_{t \in \mathcal{T}}\|\mathbf{v}_m(t) - \mathbf{v}_n(t)\|_2^2},
\end{aligned}
\label{eq:motion_gate}
\end{equation}
where $\mathbf{v}_m(t)$ is the node translation predicted by $F_{\mathrm{node}}$ in~\eqref{eq:nodemlp}, since message passing is not yet active. The scales $\sigma_g$ and $\sigma_v$ are the medians of the geodesic distance and motion discrepancy over all node edges. The second factor down-weights links between adjacent regions deforming incoherently, such as the two sides of a contracting fold. Finally, the initial support $\mathcal{S}_i^0$ can be disconnected on the node graph, for example when its Euclidean initialization picked nodes on two nearly touching walls. A minimal repair then keeps the connected component with the anchor of highest weight, refills the support with the nearest one-hop, then two-hop, neighbors of this component, and recomputes the weights.

\subsection{Multi-Level Sparse Deformation Modeling}
\label{subsec:deformation}

The deformation model computes most motion at the $M \ll N$ control nodes, adds localized motion with adaptive local nodes, and leaves only what the nodes cannot explain to bounded per-Gaussian residuals (Section~\ref{subsec:appearance}).

\subsubsection{Sparse Control-Node Prediction and Graph Message Passing}
Each control-node center is normalized by the canonical bounding box as $\tilde{\mathbf{z}}_m = (\mathbf{z}_m - \mathbf{c}_{\mathrm{bbox}})/a$, where $\mathbf{c}_{\mathrm{bbox}}$ is the box center and $a$ is half its largest extent. A shared deformation network $F_{\mathrm{node}}$ takes the positional encoding $\gamma_x(\tilde{\mathbf{z}}_m)$ with $L_x$ octaves and the temporal encoding $\gamma_t(t)$ with $L_t$ octaves. Each encoding concatenates the raw input with $\sin(2^l\,\cdot)$ and $\cos(2^l\,\cdot)$, in radians so that the motion evolves smoothly with low frequencies. The network outputs the node translation, a rotation residual, and a log-scale residual,
\begin{equation}
\big(\mathbf{v}_m(t),\, \Delta\mathbf{q}_m(t),\, \Delta\boldsymbol{\ell}_m(t)\big) \\
= F_{\mathrm{node}}\!\left(\big[\gamma_x(\tilde{\mathbf{z}}_m) \,\|\, \gamma_t(t)\big]\right).
\label{eq:nodemlp}
\end{equation}
Independent node queries do not coordinate the motion of adjacent mucosal patches, so we refine the node translations by one-hop message passing on the geodesic control-node graph,
\begin{equation}
\begin{aligned}
\mathbf{m}_m(t) &= \frac{\sum_{n \in \mathcal{N}_m^G} \omega_{mn} \begin{bmatrix} \mathbf{v}_n(t) - \mathbf{v}_m(t) \\ \mathbf{z}_n - \mathbf{z}_m \end{bmatrix}}{\sum_{n \in \mathcal{N}_m^G} \omega_{mn}}, \\
\widetilde{\mathbf{v}}_m(t) &= \mathbf{v}_m(t) + F_G(\mathbf{m}_m(t)),
\end{aligned}
\label{eq:graph_mp}
\end{equation}
where $\mathcal{N}_m^G$ is the graph neighborhood of node $m$ and $F_G$ is a lightweight residual network that maps the six-dimensional message $\mathbf{m}_m(t)$ of relative motion and spatial offsets to a translation correction. Its last layer is initialized to zero, so that $\widetilde{\mathbf{v}}_m = \mathbf{v}_m$ when message passing starts. Because the message is averaged over geodesic neighbors, a node is corrected toward the motion of the tissue around it rather than toward a node across the lumen. Rotation and log-scale residuals are taken directly from $F_{\mathrm{node}}$.

\subsubsection{Learnable Graph-Connected Deformation Blending}
To transfer the coordinated node motion smoothly to the Gaussians, each Gaussian expands its support $\mathcal{S}_i$ from $K_0$ to $K_B$ nodes by connected growth within two hops on the control-node graph. Each node $m \in \mathcal{S}_i$ is scored by the normalized distance $\xi_{im} = \|\mathbf{x}_i - \mathbf{z}_m\|_2^2 / (2h_{\mathrm{anc}(i)}^2)$, where $h_{\mathrm{anc}(i)}$ is the median incident edge length of the main anchor node of Gaussian $i$, and $\pi_{im} = \mathrm{softmax}_m(-\xi_{im})$. The new nodes $\mathcal{S}_i^{\mathrm{new}} = \mathcal{S}_i \setminus \mathcal{S}_i^0$ receive the prior mass $b_i = \mu_B \sum_{m \in \mathcal{S}_i^{\mathrm{new}}} \pi_{im} / \sum_{m \in \mathcal{S}_i} \pi_{im}$, shared in proportion to their scores as $p_{im}^{\mathrm{target}} = b_i\,\pi_{im}/\sum_{n \in \mathcal{S}_i^{\mathrm{new}}} \pi_{in}$, while the initial anchors keep their relative weights, $p_{im}^{\mathrm{target}} = (1-b_i)\,p_{im}^0$. With $p_{im}^0 = 0$ for the new nodes, the prior moves linearly to this target as $p_{im}(\tau) = p_{im}^0 + \alpha_B(\tau)(p_{im}^{\mathrm{target}} - p_{im}^0)$, where $\alpha_B(\tau) = \mathrm{clamp}((\tau-\tau_B)/\Delta\tau_B,0,1)$. Combining $p_{im}(\tau)$ with learnable per-link logits $\delta_{im}$ gives normalized blending weights that do not depend on the time $t$,
\begin{equation}
w_{im} = \frac{p_{im}(\tau)\exp(\delta_{im})}{\sum_{n \in \mathcal{S}_i} p_{in}(\tau)\exp(\delta_{in})}.
\label{eq:blend_weights}
\end{equation}
Each Gaussian thus follows the same nodes in every frame and cannot switch to the opposite wall when walls come close. The same weights blend all geometric channels, which keeps translation, rotation, and scale coupled,
\begin{equation}
\begin{aligned}
\mathbf{d}_i^{\mathrm{macro}}(t) &= \sum_{m \in \mathcal{S}_i} w_{im}\,\widetilde{\mathbf{v}}_m(t), \\
\Delta\mathbf{q}_i(t) &= \sum_{m \in \mathcal{S}_i} w_{im}\,\Delta\mathbf{q}_m(t), \\
\Delta\boldsymbol{\ell}_i(t) &= \sum_{m \in \mathcal{S}_i} w_{im}\,\Delta\boldsymbol{\ell}_m(t).
\end{aligned}
\label{eq:macro_blend}
\end{equation}
To stop unphysical primitive distortion from imitating tissue motion, $\Delta\mathbf{q}_i(t)$ and $\Delta\boldsymbol{\ell}_i(t)$ are clamped elementwise to $\pm \gamma_q|\mathbf{q}_i|$ and $\pm \gamma_\ell|\boldsymbol{\ell}_i|$ before being added to the canonical attributes. The quaternion is then normalized, the log-scales are clamped to $[-\ell_{\max},\ell_{\max}]$, and each scale axis is capped at $\gamma_s\,e_{\mathrm{cam}}$, where $e_{\mathrm{cam}}$ is the extent of the training cameras.

\subsubsection{Adaptive Local Deformation via Adaptive Local Nodes}
\label{subsubsec:local_nodes}
Even after graph-guided blending, localized peristaltic contractions and high-curvature segments can move at a finer scale than the control-node spacing. Instead of increasing $M$ everywhere, ColonGraph adds at most $C_{\max}$ adaptive local nodes where the node motion underfits. At the fixed iteration $\tau_L$, a frozen pass renders every training view once and computes the gradients of the RGB and depth losses with respect to the deformed Gaussian centers. Each geometry node $m$ is then scored by
\begin{equation}
\begin{aligned}
\Psi_m &= \beta_p\,\widehat{\mathrm{photo}}_m + (1 - \beta_p)\,\tfrac{1}{2}\big(\widehat{\mathrm{stretch}}_m + \widehat{\mathrm{bend}}_m\big), \\
\mathrm{photo}_m &= \sqrt{D_m H_m},
\end{aligned}
\label{eq:local_score}
\end{equation}
where $D_m$ is the support-weighted mean gradient magnitude of the Gaussians attached to node $m$ and $H_m$ is the spread of their mean gradient vectors. The term $\mathrm{stretch}_m$ is the root-mean-square relative change in the lengths of the node-graph edges at $m$ over the times $\mathcal{T}$, measured against the first of these times. The term $\mathrm{bend}_m$ is the root-mean-square change in the cosines between these edges, measured in the same way. Each term is normalized to $[0,1]$ by its 5th and 95th percentiles over all nodes, so a high score marks strong, inconsistent gradients or a strongly deforming neighborhood. Nodes are visited in decreasing order of $\Psi_m$, and after the first 16 admissions, only nodes whose standardized score exceeds one are accepted. A candidate needs at least $N_{\mathrm{par}}$ observed Gaussians in its support. Its local node is placed at the centroid of the half of these Gaussians that lies farther from $\mathbf{z}_m$ after a split along their main gradient direction. It must keep at least one tenth of the median support radius from all other nodes. The local node owns at least $N_{\mathrm{sub}}$ Gaussians that no other local node owns. Each owned Gaussian receives the compact Wendland weight $\iota_i = (1-\zeta_i)^4(4\zeta_i+1)\,p_{im}/\max_k p_{km}$, where $\zeta_i \in [0,1]$ is its distance to the local node divided by twice the median distance of the owned Gaussians.

Each local node $r$ follows its own trajectory $\mathbf{B}_r\boldsymbol{\phi}(t)$ with learnable coefficients $\mathbf{B}_r \in \mathbb{R}^{3\times (2L_{\mathrm{loc}}+1)}$ and the low-frequency basis $\boldsymbol{\phi}(t) = [t, \sin t, \dots, \sin 2^{L_{\mathrm{loc}}-1}t, \cos t, \dots, \cos 2^{L_{\mathrm{loc}}-1}t]^\top$, evaluated in radians on $t \in [0,1]$. The displacement is bounded by the trust radius $R_r = \gamma_{\mathrm{loc}}\,h_{\min}(m)$, where $h_{\min}(m)$ is the shortest node-graph edge at the parent node, and it is introduced progressively by $\alpha_{\mathrm{loc}}(\tau) = \mathrm{clamp}((\tau-\tau_L)/\Delta\tau_L,0,1)$,
\begin{equation}
\begin{aligned}
\mathbf{u}_r^{\mathrm{local}}(t) &= R_r \tanh\!\left(\frac{\|\mathbf{B}_r\boldsymbol{\phi}(t)\|_2}{R_r}\right)\frac{\mathbf{B}_r\boldsymbol{\phi}(t)}{\|\mathbf{B}_r\boldsymbol{\phi}(t)\|_2}, \\
\mathbf{d}_i^{\mathrm{local}}(t) &= \alpha_{\mathrm{loc}}(\tau)\,\iota_i\,\mathbf{u}_{r(i)}^{\mathrm{local}}(t),
\end{aligned}
\label{eq:local_deform}
\end{equation}
where $r(i)$ is the local node that owns Gaussian $i$ and $\mathbf{u}_r^{\mathrm{local}} = \mathbf{0}$ when $\mathbf{B}_r\boldsymbol{\phi}(t) = \mathbf{0}$. Because $\mathbf{B}_r = \mathbf{0}$ and $\alpha_{\mathrm{loc}} = 0$ at admission, adding a local node does not change the rendered images. The scoring pass runs once and costs one rendering and two gradient evaluations per training view.

\subsection{Decoupled Appearance Modeling and Fine-Scale Residual Refinement}
\label{subsec:appearance}

The appearance branch explains the color changes that the geometry should not explain. In colonoscopy, the moving near-field light and the deforming tissue change local brightness and chromaticity strongly, even when the geometry changes little. If these changes are not modeled, the photometric loss displaces the Gaussians to imitate the shading. ColonGraph therefore keeps a dedicated set of $M_A$ appearance nodes $\mathcal{V}_A$, placed at the control-node positions but with their own learnable features $\mathbf{a}_k \in \mathbb{R}^{d_a}$. Each Gaussian aggregates the features of its $K_A$ nearest appearance nodes $\mathcal{S}_i^A$ with fixed inverse-distance weights $w_{ik}^A$,
\begin{equation}
\mathbf{a}_i^{\mathrm{ctx}} = \sum_{k \in \mathcal{S}_i^A} w_{ik}^A \mathbf{a}_k.
\label{eq:app_ctx}
\end{equation}
Separating $\mathcal{V}_A$ from the geometry nodes keeps this context stable when the supports are repaired or expanded.

A shared lightweight trunk $F_{\mathrm{shared}}$ maps a learnable per-Gaussian embedding $\mathbf{e}_i \in \mathbb{R}^{d_e}$, the regional context $\mathbf{a}_i^{\mathrm{ctx}}$, and the temporal encoding $\gamma_t^A(t)$ with $L_t^A$ octaves to the latent feature $\mathbf{h}_i(t) = F_{\mathrm{shared}}([\mathbf{e}_i \,\|\, \mathbf{a}_i^{\mathrm{ctx}} \,\|\, \gamma_t^A(t)])$. Two heads $F_g$ and $F_\beta$ predict a bounded multiplicative gain and an additive bias for the canonical color $\mathbf{c}_i$,
\begin{equation}
\begin{aligned}
\mathbf{c}_i(t) &= \mathbf{c}_i \odot \Big(1 + \rho_g\tanh\!\big(F_g(\mathbf{h}_i(t))\big)\Big) \\
&\quad + \rho_b\tanh\!\big(F_\beta(\mathbf{h}_i(t))\big),
\end{aligned}
\label{eq:dyn_color}
\end{equation}
where $\rho_g$ and $\rho_b$ bound the modulation. The branch depends on time but not on the viewing direction, for two reasons. The light is attached to the camera, so the illumination of a surface point changes with the camera path and thus with time. The training views also follow a single path through the lumen. A view-dependent color would therefore be fitted to a narrow cone of directions and extrapolate poorly to a new trajectory. 

A third head $F_{\mathrm{micro}}$ predicts a bounded displacement $\mathbf{u}_i(t) = \tanh(F_{\mathrm{micro}}(\mathbf{h}_i(t)))$ that captures per-Gaussian geometry beyond the sparse interpolation. Its contribution is scaled by the scene extent $a$, by a progressive activation $\alpha_F(\tau) = \mathrm{clamp}((\tau - \tau_F)/\Delta\tau_F, 0, 1)$, and by an observation reliability $r_i = r_{\min} + (1 - r_{\min})\,\mathrm{clamp}(n_i^{\mathrm{vis}}/\max(\bar{n}^{\mathrm{vis}},\varepsilon),0,1)$. Here $n_i^{\mathrm{vis}}$ counts the warm-up views in which Gaussian $i$ is visible and $\bar{n}^{\mathrm{vis}}$ is the $q_{\mathrm{vis}}$-quantile of these counts, so rarely observed Gaussians receive less residual freedom. A coordination factor attenuates the residual inside the supports of active local nodes,
\begin{equation}
\begin{aligned}
\mathbf{d}_i^{\mathrm{micro}}(t) &= \alpha_F(\tau)\,\kappa_{\mathrm{micro}}\,a\,r_i \\
&\quad \cdot \Big(1 - \chi_{\mathrm{loc}}\,\alpha_{\mathrm{loc}}(\tau)\,\iota_i\Big)\,\mathbf{u}_i(t).
\end{aligned}
\label{eq:micro_disp}
\end{equation}
This coordination prevents the per-Gaussian residuals and the adaptive local nodes from competing for the same motion, while fine corrections remain possible everywhere.

\subsection{Surface-Structured Regularization and Progressive Optimization}
\label{subsec:optimization}

\subsubsection{Surface-Guided Geometric Regularization}
The surface graph also regularizes the motion. To keep motion coherent along the surface without smoothing across separate wall segments, we define a displacement coherence energy on the fixed surface-graph weights $w_{ij}^S$,
\begin{equation}
\mathcal{E}_{S}(\mathbf{d}) = \frac{1}{N}\sum_{i=1}^N \sum_{j \in \mathcal{N}_i^S} w_{ij}^S \|\mathbf{d}_i(t) - \mathbf{d}_j(t)\|_2^2.
\label{eq:surface_energy}
\end{equation}
We regularize the structured field, $\mathcal{E}_{\mathrm{node}} = \mathcal{E}_S(\mathbf{d}^{\mathrm{macro}} + \mathbf{d}^{\mathrm{local}})$, and the residual field, $\mathcal{E}_{\mathrm{micro}} = \mathcal{E}_S(\mathbf{d}^{\mathrm{micro}})$, separately, so that each motion scale stays smooth along the surface. The canonical centers $\mathbf{x}_i$ also keep changing during the dynamic optimization. We therefore maintain a slowly evolving exponential moving average (EMA) reference $\bar{\mathbf{x}}_i \leftarrow (1-\eta)\bar{\mathbf{x}}_i + \eta\mathbf{x}_i$ and penalize changes of the local differential coordinates,
\begin{equation}
\mathcal{E}_{\mathrm{canon}} = \frac{1}{N}\sum_{i=1}^N \bigg\| \sum_{j \in \mathcal{N}_i^S} w_{ij}^S \big(\boldsymbol{\Delta}_{ij} - \bar{\boldsymbol{\Delta}}_{ij}\big) \bigg\|_2^2,
\label{eq:ema_canon}
\end{equation}
where $\bar{\boldsymbol{\Delta}}_{ij} = \bar{\mathbf{x}}_j - \bar{\mathbf{x}}_i$. Since the weights $w_{ij}^S$ sum to one, the inner sum compares the offset of $\mathbf{x}_i$ from the weighted mean of its surface neighbors with the same offset in the EMA reference. It therefore measures a change of the local surface shape. Unlike a rigid anchor to the initial geometry, this penalty allows slow and smooth refinement of the canonical surface, while it resists local tearing.

\subsubsection{Unified Training Objective}
After the static warm-up, which fits the canonical Gaussians with photometric, depth, color-variance, total-variation, and Euclidean smoothing terms, ColonGraph minimizes one objective on all datasets,
\begin{equation}
\begin{aligned}
\mathcal{L}_{\mathrm{fine}} &= \mathcal{L}_{\mathrm{RGB}} + \lambda_{\mathrm{grad}}\mathcal{L}_{\mathrm{grad}} + \lambda_{\mathrm{depth}}\mathcal{L}_{\mathrm{depth}} \\
&\quad + \lambda_{\mathrm{struct}}\mathcal{L}_{\mathrm{struct}} + \mathcal{L}_{\mathrm{aux}}.
\end{aligned}
\label{eq:fine_loss}
\end{equation}
The photometric loss $\mathcal{L}_{\mathrm{RGB}}$ combines the Charbonnier penalty $\sqrt{x^2+10^{-6}}$, the structural dissimilarity $\mathrm{D\text{-}SSIM} = (1-\mathrm{SSIM})/2$, and the mean squared error (MSE) between $\hat{\mathbf{I}}_t$ and $\mathbf{I}_t$, and the Charbonnier and MSE weights are annealed linearly late in training. The edge loss $\mathcal{L}_{\mathrm{grad}}$ applies an $\ell_1$ color loss to the fraction $p_{\mathrm{grad}}$ of valid pixels with the largest input depth gradient, which sharpens high-curvature boundaries. Its weight ramps linearly from $0$ to $\lambda_{\mathrm{grad}}$ after $\tau_L$. Monocular depth priors of clinical data have an unknown, sequence-dependent scale. The depth loss $\mathcal{L}_{\mathrm{depth}} = \operatorname{mean}_{\mathcal{V}}|\widetilde{\hat{D}}_t - \widetilde{D}_t|$ therefore compares the rendered and input depth maps after dividing each by its own maximum over the valid pixels $\mathcal{V}$. The structural term $\mathcal{L}_{\mathrm{struct}} = \mathcal{E}_{\mathrm{node}} + \mathcal{E}_{\mathrm{micro}} + \mathcal{E}_{\mathrm{canon}}$ enforces surface-consistent deformation and canonical stability. Finally, $\mathcal{L}_{\mathrm{aux}}$ sums five small regularizers,
\begin{equation}
\begin{aligned}
\mathcal{L}_{\mathrm{aux}} &= \lambda_{\mathrm{flat}}(\tau)\,\operatorname{mean}_i \exp\!\big(2\min_{a}\ell_{ia}(t)\big) \\
&\quad + \lambda_{\mathrm{var}}\,\mathrm{Var}(\mathbf{c}(t)) + \lambda_{\mathrm{micro}}\operatorname{mean}_i \|\mathbf{u}_i(t)\|_2^2 \\
&\quad + \lambda_{\mathrm{KL}}\operatorname{mean}_i \mathrm{KL}(\mathbf{w}_i \,\|\, \mathbf{p}_i(\tau)) + \lambda_{\mathrm{loc}}\operatorname{mean}_r \|\mathbf{B}_r\|_F^2,
\end{aligned}
\label{eq:aux_loss}
\end{equation}
where the first term, whose weight $\lambda_{\mathrm{flat}}(\tau)$ ramps up linearly after $\tau_G$, shrinks the smallest deformed scale $\exp(\min_a \ell_{ia}(t))$ of each Gaussian so that the Gaussians flatten onto the surface. The second term bounds the global color dispersion. The remaining terms penalize the raw micro-residuals, the Kullback-Leibler (KL) divergence of the blending weights from the spatial prior, and the local-node coefficients.

\subsubsection{Progressive Optimization and Inference}
Algorithm~\ref{alg:colongraph} summarizes the progressive coarse-to-fine schedule. After $T_{\mathrm{coarse}}$ static warm-up iterations, the $T_{\mathrm{fine}}$ joint iterations first fit the canonical geometry and the node motion. Graph lifting and message passing start at $\tau_G$, learned blending at $\tau_B$, adaptive local nodes at $\tau_L$, and the micro-residuals gradually over $[\tau_F, \tau_F + \Delta\tau_F]$, so each component starts only once the coarser ones are stable. After $\tau_G$, the training camera is drawn from the mixture $P_{\mathrm{cam}}(f) = p_{\mathrm{uni}}/F + (1 - p_{\mathrm{uni}})\,w_f/\sum_{j=1}^F w_j$. This mixture combines uniform selection over the $F$ training views with sampling in proportion to an EMA (decay 0.95) of the per-frame RGB error $w_f$, which is clamped relative to its mean. At inference, the deformation and appearance modules evaluate the Gaussians for any time $t$ and pose $\mathbf{T}$ in one forward pass, which allows real-time rendering.

\begin{algorithm}[t]
\caption{Progressive Optimization of ColonGraph}
\label{alg:colongraph}
\begin{algorithmic}[1]
\REQUIRE $\{\mathbf{I}_t, \mathbf{D}_t, \mathbf{K}_t, \mathbf{T}_t\}_t$
\ENSURE $\mathcal{G}^0$, $\mathcal{V}_G$, $\mathcal{V}_A$, $\{\mathbf{B}_r\}$, $F_{\mathrm{node}}$, $F_G$, $F_{\mathrm{shared}}$
\STATE $\mathcal{G}^0 \leftarrow$ first frame \COMMENT{initialization}
\FOR{$\tau_{\mathrm{c}} = 1$ \TO $T_{\mathrm{coarse}}$}
\STATE Render~\eqref{eq:render}, update $\mathcal{G}^0$, count $n_i^{\mathrm{vis}}$ \COMMENT{warm-up}
\ENDFOR
\STATE $\mathcal{V}_G \leftarrow \mathrm{FPS}(\{\mathbf{x}_i\}, M)$, $\mathcal{V}_A \leftarrow \mathcal{V}_G$ \COMMENT{nodes}
\STATE $\mathcal{S}_i^0$, $w_{ij}^S$ by~\eqref{eq:support_overlap}--\eqref{eq:surface_weights}, $\bar{\mathbf{x}}_i \leftarrow \mathbf{x}_i$ \COMMENT{Gaussian graph}
\FOR{$\tau = 1$ \TO $T_{\mathrm{fine}}$}
\STATE Sample $t$ \COMMENT{$P_{\mathrm{cam}}$ after $\tau_G$}
\STATE $\mathbf{x}_i(t)$ by~\eqref{eq:pos_comp}, \eqref{eq:nodemlp}--\eqref{eq:macro_blend}, \eqref{eq:local_deform}, \eqref{eq:micro_disp} \COMMENT{motion}
\STATE $\mathbf{c}_i(t)$ by~\eqref{eq:app_ctx}, \eqref{eq:dyn_color} \COMMENT{appearance}
\STATE Render~\eqref{eq:render}, minimize $\mathcal{L}_{\mathrm{fine}}$~\eqref{eq:fine_loss}
\STATE $\bar{\mathbf{x}}_i \leftarrow (1-\eta)\bar{\mathbf{x}}_i + \eta\mathbf{x}_i$ \COMMENT{EMA}
\IF{$\tau = \tau_G$}
\STATE $\omega_{mn}$ by~\eqref{eq:motion_gate}, repair $\mathcal{S}_i^0$, start $F_G$~\eqref{eq:graph_mp}
\ELSIF{$\tau = \tau_B$}
\STATE $|\mathcal{S}_i| \leftarrow K_B$, start $w_{im}$~\eqref{eq:blend_weights}
\ELSIF{$\tau = \tau_L$}
\STATE $\Psi_m$ by~\eqref{eq:local_score}, add $C \le C_{\max}$ local nodes~\eqref{eq:local_deform}
\ENDIF
\ENDFOR
\end{algorithmic}
\end{algorithm}

\section{Experiments}
\label{sec:experiments}

\subsection{Experimental Setup}
\label{subsec:setup}

\begin{table*}[!t]
\centering
\caption{Quantitative Comparison on C3VDv2, DynamicColon, and EndoMapper.}
\label{tab:main_sota}
\footnotesize
\setlength{\tabcolsep}{3.6pt}
\renewcommand{\arraystretch}{1.05}
\begin{tabular*}{\textwidth}{@{\extracolsep{\fill}}l||ccc|cccccc|ccc@{}}
\toprule
& \multicolumn{3}{c}{C3VDv2} & \multicolumn{6}{c}{DynamicColon} & \multicolumn{3}{c}{EndoMapper} \\
\cmidrule(lr){2-4}\cmidrule(lr){5-10}\cmidrule(lr){11-13}
Method & PSNR$\uparrow$ & SSIM$\uparrow$ & LPIPS$\downarrow$ & PSNR$\uparrow$ & SSIM$\uparrow$ & LPIPS$\downarrow$ & CH$\downarrow$ & HD95$\downarrow$ & $\mathrm{MSE}_D\downarrow$ & PSNR$\uparrow$ & SSIM$\uparrow$ & LPIPS$\downarrow$ \\
\midrule
Deform3DGS~\cite{yang2024deformable} & 28.02 & 0.749 & \underline{0.425} & 28.58 & 0.930 & 0.256 & 0.449 & 1.023 & 0.0431 & 26.19 & 0.859 & 0.406 \\
Endo-4DGS~\cite{huang2024endo4dgs} & 27.79 & 0.734 & 0.515 & 32.01 & 0.949 & \underline{0.209} & 0.354 & 1.012 & \underline{0.0017} & \underline{28.43} & \underline{0.876} & 0.381 \\
SurgicalGS~\cite{chen2025surgicalgs} & 27.54 & 0.749 & 0.433 & 28.65 & 0.930 & 0.254 & 0.451 & 1.026 & 0.0057 & 23.27 & 0.821 & 0.468 \\
Endo-4DGX~\cite{huang2025endo4dgx} & 26.52 & 0.715 & 0.589 & 30.87 & 0.942 & 0.240 & 0.390 & 1.011 & 0.0032 & 28.27 & 0.864 & \textbf{0.317} \\
ColonSplat~\cite{smolak2026colonsplat} & \underline{28.31} & \underline{0.750} & 0.444 & \underline{33.47} & \underline{0.954} & 0.216 & \underline{0.163} & \underline{0.734} & 0.0060 & 27.30 & 0.868 & 0.391 \\
\midrule
ColonGraph (ours) & \textbf{28.80} & \textbf{0.760} & \textbf{0.406} & \textbf{35.34} & \textbf{0.960} & \textbf{0.175} & \textbf{0.039} & \textbf{0.304} & \textbf{0.0004} & \textbf{29.05} & \textbf{0.878} & \underline{0.336} \\
\bottomrule
\end{tabular*}
\end{table*}

\subsubsection{Datasets}
We use three datasets of increasing realism. DynamicColon~\cite{smolak2026colonsplat} provides RGB-D images, poses, and per-frame ground-truth point clouds for three synthetic sequences of the cecum, rectum, and transverse colon. Each is trained on 160 frames of one camera path and tested on 200 frames of another. C3VDv2~\cite{golhar2026c3vdv2} has nine deformable phantom sequences, with every eighth frame held out (438 test frames). On three clinical EndoMapper sequences~\cite{azagra2023endomapper} (\texttt{seq033\_cluster07}, \texttt{seq034\_cluster25}, and \texttt{seq034\_cluster33}), four consecutive frames are held out after every eight training frames (198 test frames), and all methods share the estimated poses and monocular depth. On DynamicColon, Gaussians are initialized from the first point cloud, as in~\cite{smolak2026colonsplat}, and elsewhere from the first depth map.

\begin{figure}[!t]
\centering
\includegraphics[width=\columnwidth]{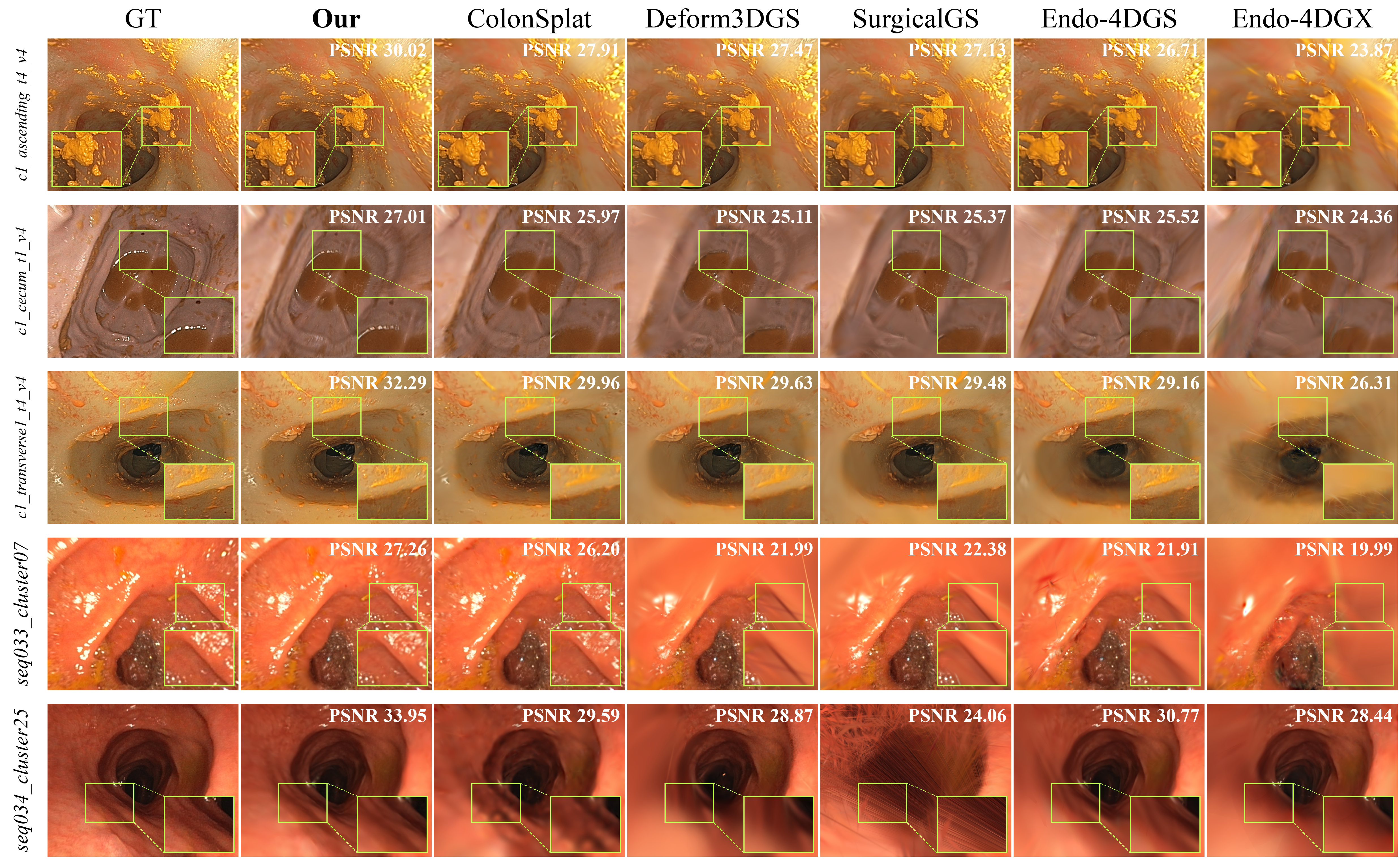}
\caption{Qualitative results on test frames of C3VDv2 and EndoMapper.}
\label{fig:qualitative_rgb}
\end{figure}

\subsubsection{Evaluation Metrics}
Rendering is measured by the peak signal-to-noise ratio (PSNR), the structural similarity index measure (SSIM)~\cite{wang2004ssim}, and the learned perceptual image patch similarity (LPIPS)~\cite{zhang2018lpips}. Fold PSNR on \texttt{data\_transverse} uses the 10\% of valid pixels with the largest depth gradient, and $\mathrm{MSE}_D$ is the mean squared error between the per-frame max-normalized rendered and ground-truth depths on DynamicColon. For the 3D metrics, each visible Gaussian contributes 1 to 10 points within its deformed ellipsoid in proportion to its opacity, as in ColonSplat~\cite{smolak2026colonsplat}. These points are compared with the ground truth by the symmetric squared Chamfer distance (CH)~\cite{fan2017pointset} and the 95th-percentile Hausdorff distance (HD95)~\cite{taha2015metrics}, in the native units of DynamicColon. The precision $P_\theta$, recall $R_\theta$, and F-score $F_\theta$~\cite{knapitsch2017tanks} at $\theta \in \{0.10, 0.20, 0.50\}$ separate off-surface outliers from missing coverage. Efficiency is measured by the rendering speed in frames per second (FPS), the peak GPU memory, and the training time per scene, including graph construction and local-node selection. Each method is trained once per scene, and dataset scores are unweighted means over sequences. Tables show the best results in bold and the second best underlined.

\subsubsection{Baselines and Implementation Details}
\label{subsubsec:impl}
We compare with five dynamic 3DGS methods, the per-Gaussian deformation models Deform3DGS~\cite{yang2024deformable} and SurgicalGS~\cite{chen2025surgicalgs}, the HexPlane methods Endo-4DGS~\cite{huang2024endo4dgs} and Endo-4DGX~\cite{huang2025endo4dgx}, and the colonoscopy method ColonSplat~\cite{smolak2026colonsplat}. All baselines use their official code with default schedules, losses, and density control. ColonSplat shares the schedule, depth loss, and fixed number of Gaussians of ColonGraph, whereas the other baselines densify and prune. All methods run on one NVIDIA RTX~A4000 GPU with PyTorch~2.6.0 and CUDA~12.6.
ColonGraph uses one configuration for all datasets, with $M = 2{,}000$ control nodes, $K_G = 6$, $K_S = 16$, $\lambda_n = 3$, and $\epsilon_s = 0.2$ for the graphs~\eqref{eq:surface_cost}, $K_0 = 4$ and $K_B = 8$ supporting nodes, and at most $C_{\max} = 150$ local nodes. Training runs $T_{\mathrm{coarse}} = 100$ warm-up and $T_{\mathrm{fine}} = 30{,}000$ Adam iterations with $\tau_G = 2{,}000$, $\tau_B = 5{,}000$, $\tau_L = 10{,}000$, $\eta = 0.002$, and $\lambda_{\mathrm{depth}} = 0.25$. 

\subsection{Comparison With State-of-the-Art Methods}
\label{subsec:sota_comparison}

\subsubsection{Quantitative Rendering and Generalization Analysis}
Table~\ref{tab:main_sota} shows that ColonGraph achieves the best overall rendering quality. Averaged over the three datasets, it reaches 31.06~dB PSNR, 0.866 SSIM, and 0.306 LPIPS, which improves on the strongest baseline, ColonSplat, by 1.37~dB in PSNR and by 12.6\% in LPIPS. Two-sided paired Wilcoxon signed-rank tests (Table~\ref{tab:stat_sig}) confirm that these gains hold across scenes. All 15 comparisons remain significant after Holm--Bonferroni correction ($p_{\mathrm{adj}} < 0.05$), with $p_{\mathrm{adj}} < 0.004$ for PSNR against every baseline.

The unseen test trajectory of DynamicColon separates consistent motion modeling from overfitting to the training views. Deform3DGS and SurgicalGS, which deform each Gaussian independently, degrade the most, whereas the HexPlane methods and ColonSplat render better but still distort contours in curved regions. ColonGraph leads on every DynamicColon metric with $35.34 \pm 4.51$~dB PSNR, and its advantage is largest on \texttt{data\_transverse}, the most curved sequence. There, it improves on ColonSplat by 4.01~dB in PSNR (32.12 vs.\ 28.11~dB) and by 5.13~dB in Fold PSNR (27.70 vs.\ 22.57~dB).

On the nine C3VDv2 phantom sequences, ColonGraph is best on every rendering metric, with $28.80 \pm 1.78$~dB PSNR against $28.31 \pm 1.53$~dB for ColonSplat. Endo-4DGS did not complete \texttt{c2\_cecum\_t1\_v4}, and on its eight completed sequences, ColonGraph still leads with 28.81 against 27.79~dB PSNR. On EndoMapper, the four-frame test gaps cause pronounced drift in SurgicalGS, Deform3DGS, and ColonSplat. ColonGraph reaches $29.05 \pm 3.70$~dB PSNR and the highest PSNR and SSIM on all clinical sequences. Endo-4DGX attains a lower LPIPS (0.317 against 0.336), as its explicit illumination model can keep fine shading, but it trains 3.3 times longer and renders 4.4 times slower (Table~\ref{tab:efficiency}).

\begin{table}[t]
\centering
\caption{Paired Wilcoxon Signed-Rank Tests of ColonGraph Against Each Baseline Over All Sequences ($n=15$, $n=14$ for Endo-4DGS). Wins Counts the Sequences Where ColonGraph Is Better, and $p_{\mathrm{adj}}$ Is Holm--Bonferroni Adjusted Over 15 Comparisons.}
\label{tab:stat_sig}
\footnotesize
\setlength{\tabcolsep}{3pt}
\renewcommand{\arraystretch}{1.08}
\begin{tabular*}{\columnwidth}{@{\extracolsep{\fill}}lcccccc@{}}
\toprule
& \multicolumn{2}{c}{PSNR} & \multicolumn{2}{c}{SSIM} & \multicolumn{2}{c}{LPIPS} \\
\cmidrule(lr){2-3}\cmidrule(lr){4-5}\cmidrule(lr){6-7}
Baseline & Wins & $p_{\mathrm{adj}}$ & Wins & $p_{\mathrm{adj}}$ & Wins & $p_{\mathrm{adj}}$ \\
\midrule
Deform3DGS & 14/15 & 0.0017 & 14/15 & 0.0072 & 11/15 & 0.0468 \\
Endo-4DGS & 13/14 & 0.0029 & 13/14 & 0.0073 & 13/14 & 0.0029 \\
SurgicalGS & 14/15 & 0.0017 & 14/15 & 0.0072 & 12/15 & 0.0161 \\
Endo-4DGX & 15/15 & $<$0.001 & 14/15 & 0.0072 & 13/15 & 0.0072 \\
ColonSplat & 14/15 & 0.0031 & 14/15 & 0.0103 & 12/15 & 0.0167 \\
\bottomrule
\end{tabular*}
\end{table}

\begin{figure}[!t]
\centering
\includegraphics[width=\columnwidth]{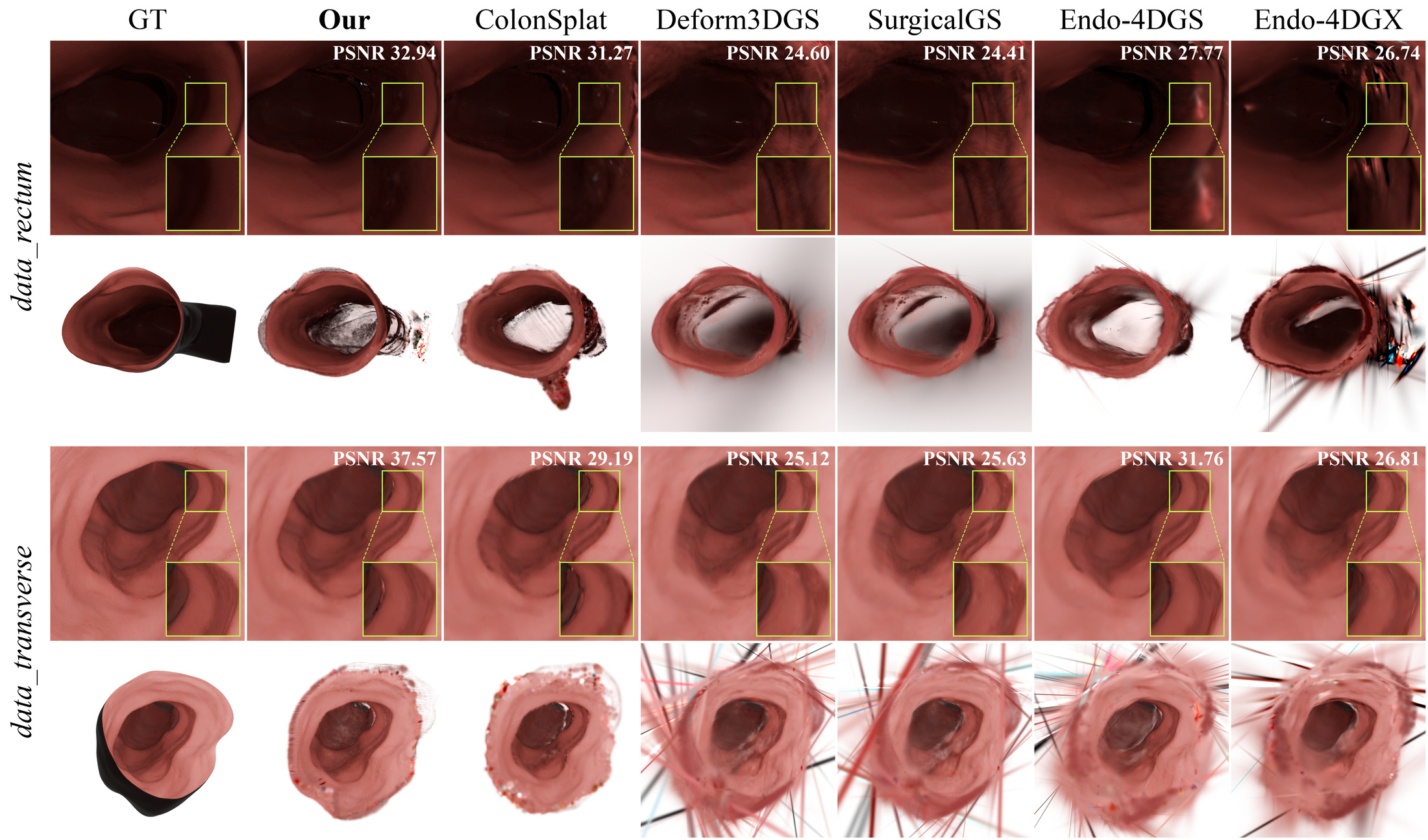}
\caption{Qualitative results on DynamicColon. For each sequence, the top row shows renders from the unseen test trajectory with per-frame PSNR, and the bottom row shows exterior 3D views with the ground-truth geometry.}
\label{fig:qualitative_dynamiccolon}
\end{figure}

\subsubsection{Three-Dimensional Geometric and Depth Accuracy}
The geometric metrics on DynamicColon (Table~\ref{tab:main_sota}) separate the methods more strongly than the image metrics do. Among the baselines, Endo-4DGS has the best image-plane depth and ColonSplat the lowest surface error. Both still drift in 3D, because per-Gaussian deformation allows displacements along viewing rays that change the depth but not the training image. ColonGraph reduces CH by 76.1\% and HD95 by 58.6\% relative to ColonSplat and has the lowest depth error. We attribute this gain mainly to the shared node motion.

\begin{figure}[!b]
\centering
\includegraphics[width=\columnwidth]{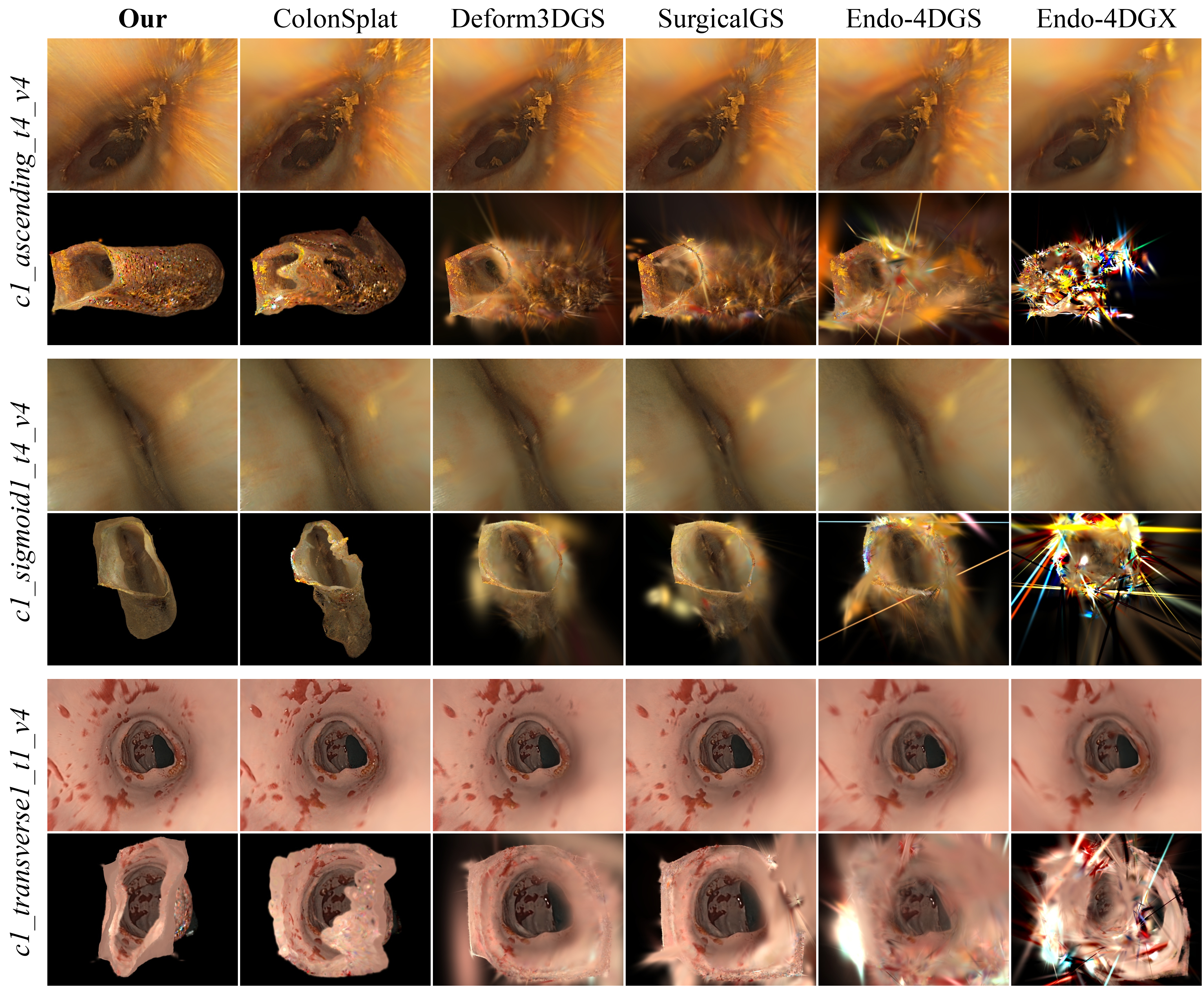}
\caption{Interior renders (top row) and exterior 3D views (bottom row) on three C3VDv2 sequences.}
\label{fig:qualitative_lookat}
\end{figure}

\begin{table}[t]
\centering
\caption{Surface Precision (P), Recall (R), and F-Score (F) on DynamicColon at Three Distance Thresholds $\theta$.}
\label{tab:surface_prf}
\scriptsize
\setlength{\tabcolsep}{1.6pt}
\renewcommand{\arraystretch}{1.1}
\begin{tabular*}{\columnwidth}{@{\extracolsep{\fill}}lccccccccc@{}}
\toprule
& \multicolumn{3}{c}{$\theta = 0.10$} & \multicolumn{3}{c}{$\theta = 0.20$} & \multicolumn{3}{c}{$\theta = 0.50$} \\
\cmidrule(lr){2-4}\cmidrule(lr){5-7}\cmidrule(lr){8-10}
Method & P$\uparrow$ & R$\uparrow$ & F$\uparrow$ & P$\uparrow$ & R$\uparrow$ & F$\uparrow$ & P$\uparrow$ & R$\uparrow$ & F$\uparrow$ \\
\midrule
Deform3DGS~\cite{yang2024deformable} & \underline{0.506} & 0.610 & \underline{0.548} & 0.650 & 0.733 & 0.686 & 0.832 & 0.886 & 0.857 \\
Endo-4DGS~\cite{huang2024endo4dgs} & 0.283 & 0.574 & 0.373 & 0.533 & 0.777 & 0.622 & 0.828 & 0.931 & 0.874 \\
SurgicalGS~\cite{chen2025surgicalgs} & 0.503 & 0.610 & 0.547 & 0.648 & 0.733 & 0.685 & 0.830 & 0.886 & 0.856 \\
Endo-4DGX~\cite{huang2025endo4dgx} & 0.410 & 0.660 & 0.502 & 0.626 & 0.781 & 0.692 & 0.830 & 0.914 & 0.869 \\
ColonSplat~\cite{smolak2026colonsplat} & 0.413 & \underline{0.724} & 0.521 & \underline{0.696} & \underline{0.884} & \underline{0.774} & \underline{0.915} & \underline{0.979} & \underline{0.945} \\
\midrule
ColonGraph (ours) & \textbf{0.509} & \textbf{0.781} & \textbf{0.605} & \textbf{0.822} & \textbf{0.941} & \textbf{0.873} & \textbf{0.987} & \textbf{0.996} & \textbf{0.991} \\
\bottomrule
\end{tabular*}
\end{table}

Table~\ref{tab:surface_prf} separates surface accuracy (precision) from completeness (recall), and ColonGraph ranks first in all nine metrics. At $\theta = 0.10$, Deform3DGS and SurgicalGS keep a competitive precision but a low recall, which indicates uncovered wall and fold regions. ColonSplat instead reaches the second-highest recall at a low precision, because some Gaussians drift off the surface. At $\theta = 0.50$, ColonGraph reaches an F-score of 0.991, whereas 8.5\% of the ColonSplat points and 16.8\% to 17.2\% of those of the other baselines remain off the surface.

\subsubsection{Qualitative Rendering and 3D Geometric Comparisons}
In Fig.~\ref{fig:qualitative_rgb}, ColonGraph keeps sharp mucosal texture, vascular patterns, and clean luminal contours. ColonSplat and Endo-4DGS oversmooth narrow crevices, Endo-4DGX blurs the image, and Deform3DGS and SurgicalGS smear it with directional streaks. Figs.~\ref{fig:qualitative_dynamiccolon} and~\ref{fig:qualitative_lookat} show where the geometric gains come from. ColonGraph keeps crisp boundaries from unseen viewpoints and a thin, contiguous wall. ColonSplat instead produces bulges, floaters, and collapsed or thickened walls, and the other baselines scatter spiky Gaussians and streaks outside the colon. On C3VDv2, these failures are hidden in the interior renders and appear only in the exterior views.

\subsection{Computational Efficiency and Memory Analysis}
\label{subsec:efficiency}

ColonGraph trains and renders the fastest and uses the least peak GPU memory of all methods (Table~\ref{tab:efficiency}). Relative to ColonSplat, it reduces the average training time by 55.8\%, renders 2.1 times faster, and lowers the peak memory by 73.2\%. It also needs 32.0\% less memory than Endo-4DGS, the second most memory-efficient method.

The HexPlane baselines ColonSplat and Endo-4DGX evaluate spatiotemporal grids at hundreds of thousands of primitives in every iteration, which prolongs optimization and raises memory. ColonGraph queries its regional deformation at only $M = 2{,}000$ control nodes, so far fewer activations are stored for backpropagation. Per Gaussian, it evaluates only the two-layer appearance trunk and the blending of eight node motions. Its shared networks contain 78.3k parameters, and the per-Gaussian embeddings $\mathbf{e}_i \in \mathbb{R}^{16}$ and blending logits $\delta_{im} \in \mathbb{R}^8$ add about 8.75 million scalars at $N = 364{,}500$. Since ColonSplat also keeps its number of Gaussians fixed, the gains over it come from the deformation model, whereas the costs of the other baselines also reflect their densification.

\begin{table}[t]
\centering
\caption{Average Training Time, Rendering Speed, and Peak GPU Memory Over the Three Datasets.}
\label{tab:efficiency}
\footnotesize
\setlength{\tabcolsep}{6pt}
\renewcommand{\arraystretch}{1.12}
\begin{tabular}{lccc}
\toprule
Method & Train (min)$\downarrow$ & FPS$\uparrow$ & Memory (GiB)$\downarrow$ \\
\midrule
Deform3DGS~\cite{yang2024deformable} & \underline{53.37} & \underline{49.64} & 5.06 \\
Endo-4DGS~\cite{huang2024endo4dgs} & 62.93 & 47.80 & \underline{2.59} \\
SurgicalGS~\cite{chen2025surgicalgs} & 68.82 & 14.35 & 5.39 \\
Endo-4DGX~\cite{huang2025endo4dgx} & 154.33 & 16.54 & 6.79 \\
ColonSplat~\cite{smolak2026colonsplat} & 105.82 & 34.05 & 6.56 \\
\midrule
ColonGraph (ours) & \textbf{46.82} & \textbf{72.44} & \textbf{1.76} \\
\bottomrule
\end{tabular}
\end{table}

\subsection{Ablation Studies}
\label{subsec:ablation}

\begin{table*}[!t]
\centering
\caption{Ablation Study on C3VDv2, DynamicColon, and EndoMapper. Each Row Changes One Part of ColonGraph and Keeps All Other Settings, and Dashes Mark Values That Are Not Reported.}
\label{tab:ablation}
\footnotesize
\setlength{\tabcolsep}{3.6pt}
\renewcommand{\arraystretch}{1.05}
\begin{tabular*}{\textwidth}{@{\extracolsep{\fill}}l||ccc|cccccc|ccc@{}}
\toprule
& \multicolumn{3}{c}{C3VDv2} & \multicolumn{6}{c}{DynamicColon} & \multicolumn{3}{c}{EndoMapper} \\
\cmidrule(lr){2-4}\cmidrule(lr){5-10}\cmidrule(lr){11-13}
Variant & PSNR$\uparrow$ & SSIM$\uparrow$ & LPIPS$\downarrow$ & PSNR$\uparrow$ & SSIM$\uparrow$ & LPIPS$\downarrow$ & CH$\downarrow$ & HD95$\downarrow$ & $\mathrm{MSE}_D\downarrow$ & PSNR$\uparrow$ & SSIM$\uparrow$ & LPIPS$\downarrow$ \\
\midrule
w/o surface-aware graph (Euclidean) & 28.91 & 0.761 & 0.406 & 35.24 & 0.959 & 0.173 & 0.043 & 0.324 & 0.00042 & 29.06 & 0.878 & 0.335 \\
w/o graph & 28.09 & 0.748 & 0.433 & 34.63 & 0.945 & 0.187 & 0.045 & 0.345 & 0.00048 & 28.35 & 0.864 & 0.359 \\
w/o adaptive local nodes & 28.68 & 0.760 & 0.408 & 35.19 & 0.960 & 0.176 & 0.043 & 0.315 & 0.00046 & 28.91 & 0.880 & 0.340 \\
500 control nodes & 22.46 & 0.730 & 0.474 & 28.99 & 0.922 & 0.204 & 0.336 & 0.646 & -- & 22.71 & 0.843 & 0.392 \\
4,000 control nodes & 28.41 & 0.751 & 0.426 & 34.95 & 0.949 & 0.183 & 0.040 & 0.300 & -- & 28.66 & 0.868 & 0.352 \\
w/o color residual & 10.91 & 0.641 & 0.673 & 17.45 & 0.809 & 0.290 & 1.369 & 1.285 & -- & 11.17 & 0.740 & 0.557 \\
\midrule
ColonGraph (full, 2,000 nodes) & 28.80 & 0.760 & 0.406 & 35.34 & 0.960 & 0.175 & 0.039 & 0.304 & 0.0004 & 29.05 & 0.878 & 0.336 \\
\bottomrule
\end{tabular*}
\end{table*}

\begin{figure}[t]
\centering
\includegraphics[width=\columnwidth]{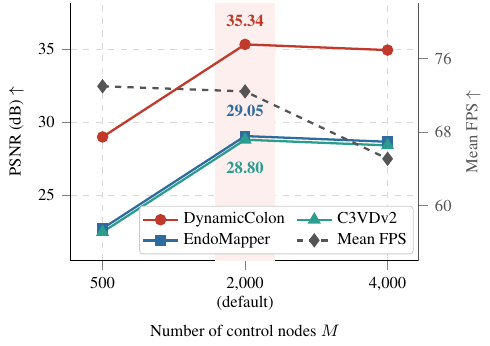}
\caption{Sensitivity to the number of control nodes $M$. PSNR on the three datasets (left axis) and mean rendering speed (right axis).}
\label{fig:ablation_analysis}
\end{figure}

\begin{figure}[t]
\centering
\includegraphics[width=\columnwidth]{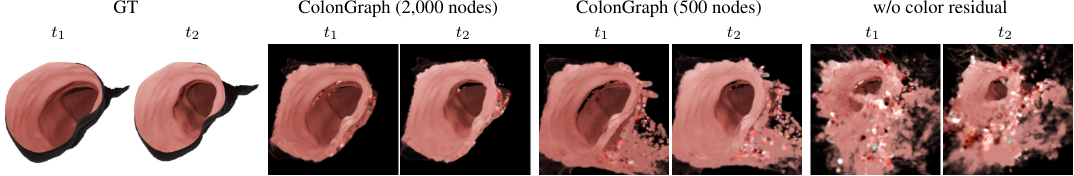}
\caption{Qualitative ablation on DynamicColon at two time steps $t_1$ and $t_2$. With 500 control nodes, parts of the wall detach, and without the color residual, the Gaussians scatter in 3D.}
\label{fig:ablation_qualitative}
\end{figure}

\subsubsection{Surface-Aware Versus Euclidean Connectivity}
The Euclidean variant (w/o surface-aware graph in Table~\ref{tab:ablation}), which replaces both graph levels by Euclidean neighborhoods, changed PSNR by at most 0.11~dB and was even slightly better on C3VDv2 and EndoMapper. On DynamicColon, however, the surface-aware graph reduced the Chamfer distance by 9.3\% and HD95 by 6.2\%. The image metrics hardly change because a single camera path can be fitted even when motion leaks between opposite walls, whereas the ground-truth surfaces of DynamicColon expose this leakage as geometric error.

\subsubsection{Role of Graph-Guided Deformation}
Removing message passing, graph-connected blending, and the surface regularizers (w/o graph) lowered PSNR by 0.70 to 0.71~dB on all three datasets and raised HD95 on DynamicColon from 0.304 to 0.345. Without the graph, node motion is no longer corrected by surface neighbors and the Gaussians are not pulled toward a coherent surface, which explains the larger tail error.

\subsubsection{Adaptive Local Nodes}
Disabling the adaptive local nodes (w/o adaptive local nodes) lowered PSNR by only 0.12 to 0.15~dB but raised the Chamfer distance on DynamicColon to 0.043, as much as the Euclidean graph did. This agrees with their role of correcting only the regions where the shared motion is insufficient. On EndoMapper, SSIM was slightly higher without them (0.880 vs.\ 0.878).

\subsubsection{Number of Control Nodes}
The number of control nodes $M$ sets the balance between motion detail and regularization (Fig.~\ref{fig:ablation_analysis}). With $M=500$, PSNR fell by 6.34 to 6.35~dB and the Chamfer distance on DynamicColon rose to 0.336, and Fig.~\ref{fig:ablation_qualitative} shows walls that detach into debris because large patches must follow a single node. With $M=4{,}000$, PSNR fell by 0.39~dB and rendering slowed, while the geometry stayed close to that of $M=2{,}000$. Each node is then supported by fewer Gaussians and observations, so its motion is less constrained. We therefore use $M=2{,}000$ for all datasets. 

\subsubsection{Decoupled Appearance}
Removing the time-varying color modulation (w/o color residual) reduced PSNR to 10.91, 17.45, and 11.17~dB on C3VDv2, DynamicColon, and EndoMapper, and Fig.~\ref{fig:ablation_qualitative} shows Gaussians that scatter in 3D. This collapse suggests that, without this branch, the geometry absorbs the brightness changes of the moving light.

\subsection{Limitations}
\label{subsec:limitations}
ColonGraph renders a reconstructed colon in real time (60.76 to 94.87~FPS), but per-scene training remains offline (34.9 to 57.3~min). The system therefore suits retrospective uses such as procedure review, coverage assessment, simulation, and training-data synthesis rather than live intraoperative mapping. It has four limitations. First, it relies on external camera poses and depth maps, and the relative depth used on clinical data leaves the metric scale unknown. Second, its view-independent color cannot predict how specular highlights move between views. Third, the graph is built from Euclidean neighborhoods and then kept fixed. The surface-aware cost~\eqref{eq:surface_cost} and the support repair reduce wrong links, but links formed where walls touch may persist, and an extreme collapse or tear of the lumen is not handled. Fourth, the fixed Gaussians from one frame cannot grow into mucosa revealed later. In addition, one value of $M=2{,}000$ gives about 17 to 182 Gaussians per node on DynamicColon and C3VDv2, whose initial point counts range from 34,262 to 364,500. Future work will build the graph and the Gaussian set incrementally and estimate the poses jointly within a dynamic SLAM system.

\section{Conclusion}
\label{sec:conclusion}

We presented ColonGraph, a dynamic 3DGS framework for colonoscopy that shares tissue motion along the colon surface through a sparse surface-aware deformation graph. Control nodes predict the shared motion, adaptive local nodes and bounded residuals refine it where it is insufficient, and a decoupled appearance branch absorbs the illumination changes. On C3VDv2, DynamicColon, and EndoMapper, ColonGraph achieved the highest PSNR and SSIM and reduced the Chamfer distance on DynamicColon by 76\% relative to ColonSplat. It also trained in 46.82~min, rendered at 72.44~FPS, and needed 1.76~GiB of peak GPU memory on average. Future work will extend it to online intraoperative mapping.

\end{document}